%% file: paper.tex
\documentclass[]{tencent_hunyuan}

\usepackage[utf8]{inputenc}
\usepackage{amsmath}
\usepackage{amsfonts}
\usepackage{amssymb}
\usepackage{booktabs}
\usepackage{tabularx}
\usepackage{multirow}
\usepackage{enumitem}
\usepackage{float}
\usepackage{algorithm}
\usepackage{algorithmic}
\usepackage[most]{tcolorbox}

\newtcolorbox{placeholderbox}{
  enhanced,
  colback=hunyuansky!4!white,
  colframe=hunyuanblue!70!white,
  boxrule=0.5pt,
  arc=2.5mm,
  left=2mm,
  right=2mm,
  top=1.5mm,
  bottom=1.5mm
}

\definecolor{worldclawpurple}{HTML}{3A2465}

\newcommand{\worldclawfont}{\fontsize{23}{26}\selectfont\bfseries\sffamily}
\newcommand{\worldclawwordmark}{%
  {\worldclawfont\color{worldclawpurple} WorldClaw 2.0}%
}
\title{%
  {\worldclawfont\raisebox{-0.28em}{\includegraphics[height=1.2em]{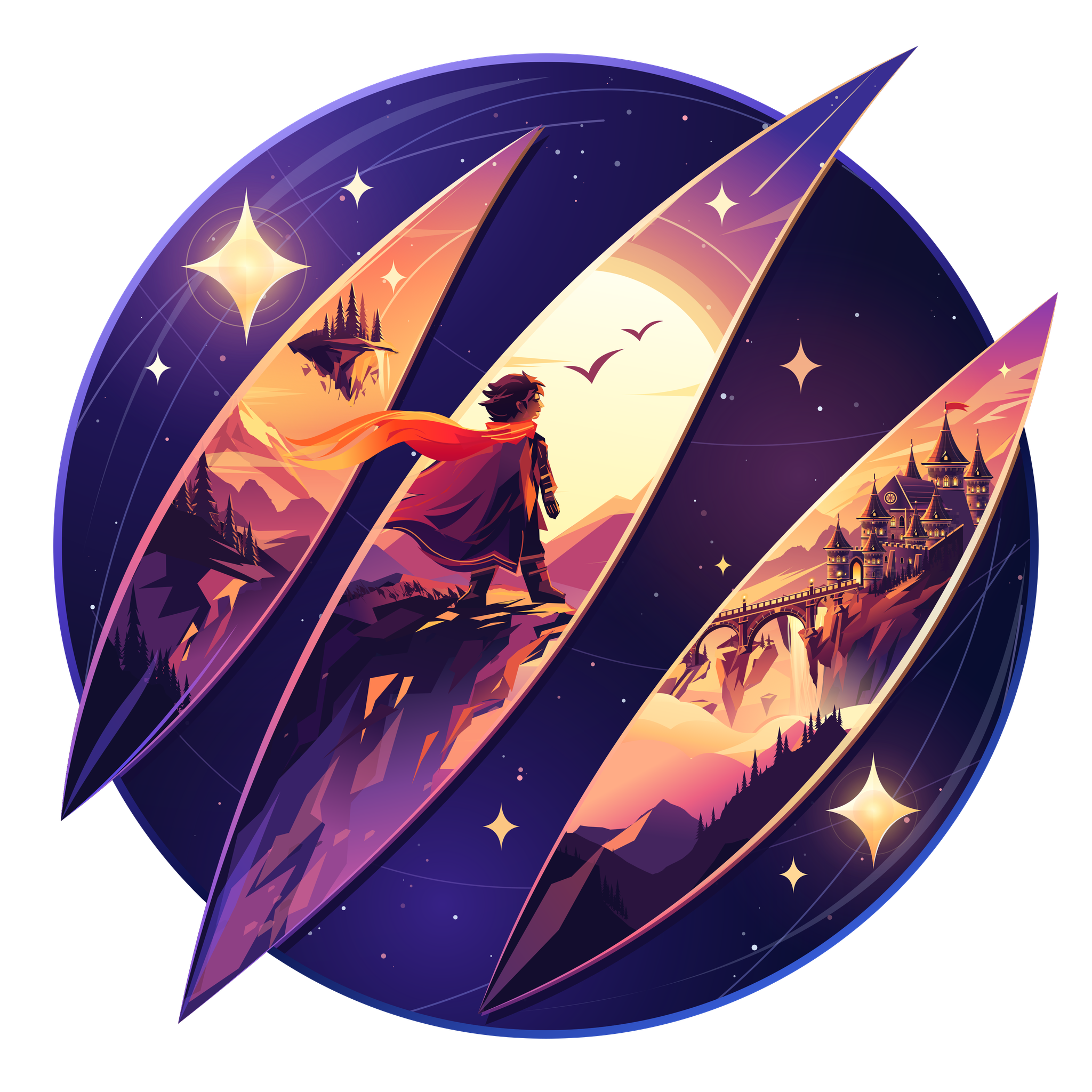}}}%
  \hspace{0.18em}%
  \worldclawwordmark%
  \\[0.45em]%
  Agentic Generation of Interactive 3D Worlds%
}
\affiliation{Tencent Hunyuan}

\abstract{
Authoring an interactive 3D world requires the layout of a scene, the movable parts of its objects, and the motions of its characters to support the activities. We present \textbf{WorldClaw~2.0}, a multi-agent framework for building and revising such worlds from text, reference images, or coarse 3D geometry. Hy4 develops a shared world script, constructs the terrain, and populates it with generated, retrieved, or procedurally modeled assets. GPT-6.3~Astra or Claude Opus~5.5 then refines the scene using rendered views. To enable scripted interactions, the agents define joints for movable parts and adapt motions to the human, animal, and mechanical characters they generate. Agents use MuJoCo to simulate these interactions offline for verification and in real time during exploration. Across diverse prompts and visual styles, WorldClaw~2.0 generates spatially coherent environments in which detailed assets remain individually editable, characters can move and interact, and objects respond to contact and applied forces.
}

\date{\today}
\checkdata[Project Page]{\url{https://tencent-hunyuan.github.io/Hunyuan3D-WorldClaw}}

\begin{document}
\maketitle

\clearpage
\tableofcontents
\clearpage

\input{sections/1.introduction}
\input{sections/2.method}

\input{sections/3.experiments}
\input{sections/4.relatedwork}
\input{sections/6.conclusion}

\input{sections/appendix}
\newpage

\bibliographystyle{plainnat}
\bibliography{reference}

\clearpage

\end{document}

%% file: sections/1.introduction.tex
\section{Introduction}

Recent advances in 3D content generation have made it possible to explore open-ended worlds specified through text or visual references. A freely explorable world must feel coherent as a whole and remain convincing up close, down to the shape of an object, the texture of its surface, and the way its material catches the light. Games and robotics simulations place a further demand on these worlds: characters need space to move, and objects must respond to contact in ways consistent with their geometry and intended use. Creating a world for production is thus an iterative process in which designers refine its appearance through inspection and its behavior through interaction.

The emergence of 3D world models has renewed interest in the longstanding problem of generating large, explorable environments. A persistent challenge in creating production-ready scenes is to populate them with a wide variety of finely detailed assets while preserving the object-level or part-level control required for editing and simulation. We review four broad approaches to 3D scene generation: procedural content generation (PCG), image and video lifting, native 3D diffusion, and scene construction with multimodal agents.
\textbf{PCG} methods encode the construction of terrain, vegetation, and built structures in reusable programs~\cite{raistrick2023infinite}. A single rule can govern many instances, giving creators control over variation across a large environment. Introducing a landform or asset outside the scope of the available generators, however, requires additional modeling rules.
\textbf{Image and video lifting} reconstruct 3D scenes from generated images or videos using depth estimation or multi-view reconstruction. They inherit the visual diversity of image and video generators, but surfaces unseen in the generated views may be poorly reconstructed.
\textbf{Native 3D diffusion} generate directly in a voxel grid, distance field, or 3D Gaussian representation and provide different viewpoints a common geometric basis~\cite{ren2024xcube,wu2024blockfusion,meng2025lt3sd}. The range of structures and spatial arrangements these models learn, however, depends on the diversity of available 3D training scenes.
\textbf{Multi-modality agents} can plan layouts, select or generate assets, and revise a scene after inspecting rendered views~\cite{yang2024holodeck,yang2026sceneweaver,xia2026sage,pfaff2026scenesmith}. Building a scene from scratch, however, can require repeated rounds of model inference, tool execution, and visual inspection. The cost of these rounds accumulates when many assets need individual attention. Asset fidelity poses a separate challenge. When an agent models a complex object directly in code, it can reproduce the overall silhouette yet omit fine structures or leave parts disconnected, even when the modeling script executes successfully~\cite{gao20263dcodebench}. Even well-formed assets can interfere with one another once they are assembled and set in motion. Assessing the resulting world therefore requires both static inspection of its visual coherence and simulation to test whether the interactions required by the intended application are physically plausible.

WorldClaw~1.0~\cite{guo2026worldclaw} used a coarse-to-fine approach to generate large, explorable 3D worlds from text. It first established the global layout and terrain, then populated selected regions with detailed, individually editable objects. To make these worlds playable, artists still had to refine assets, rig movable parts, and adapt character motions. Without real-time simulation during authoring, traversal and clearance problems could go undetected until in-engine testing.

In this technical report, we present \textbf{WorldClaw~2.0}, a creative workshop for authoring interactive 3D worlds from text, reference images, or coarse 3D geometry. It extends the scope of generation from the layout and appearance of a scene to the characters that inhabit it and the physical interactions its objects support. A shared world specification guides the construction of terrain, objects, and characters. An independent review agent compares rendered views with the specified layout and style, while the authoring agents examine contact and motion during scripted simulations. If either check reveals a discrepancy, the authoring agents revise the relevant assets and verify the changes through rendering or simulation.

The main contributions of this work are summarized as follows:
\begin{itemize}[leftmargin=*,nosep]
    \item We propose a multi-agent workshop to autonomously develop a world script from multimodal inputs and generate 3D dynamic scenes and cast of human, animal, and mechanical characters.

    \item We decompose objects into editable part hierarchies, assign behaviors to individual components, and enrich their surroundings with smaller assets and surface details.

    \item We integrate geometry, texture, and physical fields in a shared scene representation for real-time walkthroughs and physics-based interaction.
\end{itemize}

%% file: sections/2.method.tex
\section{Method}
\label{sec:method}

\begin{figure}[H]
    \centering
    \includegraphics[width=\linewidth]{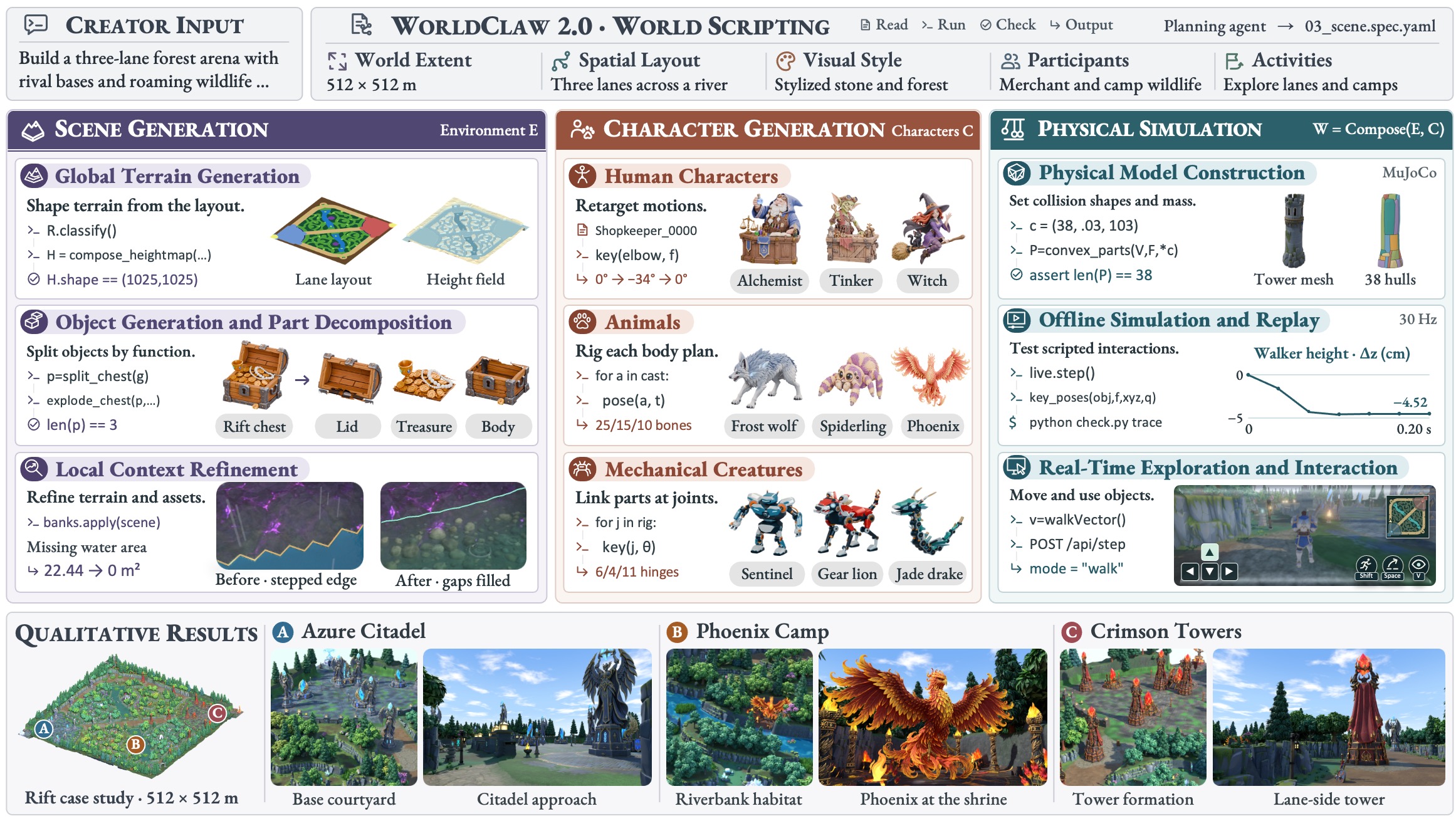}
    \caption{\textbf{Overview of WorldClaw~2.0.} The planning agent translates a brief for a three-lane forest arena into a world script specifying the layout, characters, and activities. The scene agent shapes the terrain and decomposes interactive objects, as illustrated by the lid, body, and contents of the treasure chest. The same script guides motion generation for human, animal, and mechanical characters. A shared physical model supports offline testing of scripted actions and real-time interaction in the assembled world.}
    \label{fig:pipeline}
\end{figure}

As illustrated in Figure~\ref{fig:pipeline}, WorldClaw 2.0 iteratively constructs editable 3D worlds from text, reference images, or coarse 3D geometry. The resulting worlds range from stylized cartoon settings to realistic environments and support real-time exploration and physically simulated interactions between characters and scene objects. At each authoring round \(k\), the creator can supply any combination of text instructions \(q_k\), reference images \(\mathcal{I}_k\), and a coarse 3D scene representation \(\mathcal{G}_k\), such as a large-scale point cloud or a set of 3D Gaussians. The initial inputs establish the world. After exploring it, the creator can extend the setting, revise an asset, or change an action. The environment \(\mathcal{E}_k\) comprises the terrain and scene objects. The set \(\mathcal{C}_k\) comprises the characters in the world and their associated motions. Characters may take human, animal, or mechanical form and may serve as player avatars or non-player characters (NPCs). Placing these characters in the environment's coordinate system yields the current world \(\mathcal{W}_k\).

Let \(\mathcal{P}_k\) denote the world script at round \(k\). We summarize one authoring round as
\begin{equation}
    \begin{aligned}
        \mathcal{P}_k &= F_{\mathrm{script}}(\mathcal{P}_{k-1},\mathcal{W}_{k-1},q_k,\mathcal{I}_k,\mathcal{G}_k),\\
        (\mathcal{E}_k,\mathcal{C}_k) &= F_{\mathrm{author}}(\mathcal{E}_{k-1},\mathcal{C}_{k-1},\mathcal{P}_k),\\
        \mathcal{W}_k &= \operatorname{Compose}(\mathcal{E}_k,\mathcal{C}_k).
    \end{aligned}
    \label{eq:wc2-generation}
\end{equation}
For a new world, the initial script and scene are empty. On later rounds, the agents work from the existing assets and placements. A change to an activity can require coordinated edits to the environment and its characters, while a change to a surface material can be confined to the affected asset.

\subsection{World Scripting}
The planning agent interprets each instruction in the context of the current script and scene. It identifies which requirements are new, which earlier decisions the creator wishes to revise, and which constraints still apply. Text can specify dimensions, spatial relationships, and intended activities. Visual references can establish an overall art direction, such as a realistic or cartoon style, or guide the silhouette, proportions, and material of a particular asset. Coarse 3D geometry, when available, provides spatial constraints on terrain relief, building footprints, and the relative positions of landmarks. The script records the scope of each reference so that a scene-wide style choice guides terrain, objects, and characters consistently.

The script links each activity to a location, its participants, the objects they use, and any prerequisite actions. Retrieving an item from a cabinet, for instance, requires an accessible interior, an opening mechanism, and sufficient room for the character to reach inside. These requirements guide object construction and motion design and give the creator concrete interactions to evaluate in the next revision.

\subsection{Scene Generation}
The scene agent constructs the environment as a whole, using the current script to establish its extent, layout, and intended uses. It builds the terrain in world coordinates, then determines the dimensions, orientation, and placement of objects relative to the terrain and to assets already present. The scene-wide style guides the choice of geometry and surface materials across these operations.

As the environment takes shape, the agent inspects the assembled geometry at scene and object scales. It checks whether objects rest on their intended supports, whether routes and openings retain sufficient clearance, and whether interactive components have space to move. These checks guide local edits to asset geometry, placement, and surrounding detail within the same scene.

\subsubsection{Global Terrain Generation}
The terrain plan sets the world extent, relative elevations, and positions of landmarks and routes. We use a height field \(H(x,y)\) for the broad surface relief and local signed distance fields \(d_j(\mathbf{x})\) for features that occupy several elevations at the same horizontal location. Their respective surfaces are
\begin{equation}
    \mathcal{S}_H = \{(x,y,H(x,y)) \mid (x,y)\in\Omega\}, \qquad
    \mathcal{S}_j = \{\mathbf{x}\in\Omega_j \mid d_j(\mathbf{x})=0\},
    \label{eq:wc2-terrain}
\end{equation}
where \(\Omega\) is the terrain footprint and \(\Omega_j\) is the local 3D domain of feature \(j\). A valley floor can be described by \(H\), whereas the roof and underside of a rock arch require a volumetric description. This distinction allows the agent to add caves, overhangs, and other local formations while retaining the scale and layout of the surrounding landscape. Reusable assets provide finer detail, such as exposed rocks and vegetation. Their placement and material scale are inspected in both landscape and close-up views.

\subsubsection{Object Generation and Part Decomposition}
The scene agent uses each object's intended dimensions, appearance, and function to choose how to construct it. It can generate a textured mesh with Hunyuan3D~\cite{yang2024hunyuan3d, lai2025hunyuan3d, zhao2025hunyuan3d, hunyuan3d2025hunyuan3d}, retrieve a suitable model from internal game asset library, or write and execute a modeling script to construct the mesh directly. Scripted modeling is particularly useful for structures such as railings, where the span, post spacing, and cross section can be specified explicitly. The agent scales, orients, and places the resulting mesh in the scene. It can then refine the geometry and materials or decompose an interactive object into functional parts while retaining the instance's world transform.

For an interactive object, the agent inspects multiple views and, where needed, cross sections of the mesh to identify the supporting structure and the components that move together. Assembly and motion determine the part hierarchy. A cabinet handle remains attached to its door, whereas the door is a separate component relative to the fixed frame. For each movable component, the agent identifies its parent, defines a joint in local coordinates, and specifies the permitted motion about or along its axis. The resulting hierarchy lets a creator edit a component or change its motion while retaining its relation to the rest of the asset.

Articulation can expose geometry that was hidden in the initial model. The agent completes the corresponding cavities, panel backs, and cut surfaces, matching the texture scale and material of adjacent parts. It then applies the intended control through a full motion cycle, inspecting intermediate poses for interpenetration, clearance, and alignment. For a drawer, this checks both that the moving assembly follows the runners and that the cabinet provides sufficient internal space throughout its travel.

\subsubsection{Local Context Refinement}
Procedural terrain can capture the broad relief of a setting while giving distinct locations similar contours and ground cover. Objects placed individually may likewise bear little relation to the local topography or to one another. An independent review agent evaluates the assembled scene against the world script and any visual references. In wider views, it examines transitions between landforms, how routes follow or cross slopes, and whether object groupings reflect the intended use of each site. In close-up views, it flags overly regular geometry, conspicuous texture repetition, and material finishes that conflict with the intended style. The main scene agent uses this feedback to reshape terrain, adjust ground materials, regroup objects, or refine individual assets, then renders the edited area for review.

\subsection{Character Generation}
For each character, the world script specifies an appearance, a role, and a set of actions. We generate a textured character mesh from the description or reference image, or adapt an existing character when one is supplied. The motion representation depends on the character's anatomy and on which parts of its body must deform, articulate, or maintain contact during the action.

\paragraph{\textbf{Human characters.}}
We use the Omni Rigging and Omni Skinning APIs to construct a humanoid skeleton and assign skinning weights. The agent establishes a semantic correspondence between the target skeleton and source motions from the Standard edition of Quaternius's Universal Animation Library. In Blender, the motions are retargeted with adjustments for the character's rest pose, bone orientations, and limb proportions. Inverse kinematics and foot-contact correction refine locomotion, while actions involving props require additional hand-pose and grip adaptation. The resulting clips are inspected for joint deformation and contact consistency.

\paragraph{\textbf{Animals.}}
Animal animation follows a morphology-aware process in which the agent examines the mesh's body structure, appendage connectivity, and intended movement. These observations guide the skeleton topology, joint placement, and assignment of deformable and rigid regions. Skinning weights are computed locally using volumetric geodesic distances, bone-heat diffusion, and skeletal connectivity constraints. Available skeleton templates include quadruped, bird, and serpentine structures, together with a generic branching template for additional body plans. Motion generation uses dedicated quadruped and bird controllers or generic procedural routines, with further adaptation required for other anatomies and actions.

\paragraph{\textbf{Mechanical creatures.}}
The agent identifies rigid links and their connections, separates components where articulation is required, and assigns local joint axes and limits. Motion is applied through this assembly so that connected links retain their shape. Inspecting the swept motion reveals misplaced pivots and collisions between neighboring parts that may be invisible in the rest pose.

\subsection{Physical Simulation}
We use MuJoCo~\cite{todorov2012mujoco} to give the generated world \(\mathcal{W}=\mathcal{W}_k\) physical behavior, allowing objects to move and interact under applied forces and contact. To construct its physical model \(\Phi\), we derive collision geometry from the terrain and object meshes and align it with the visible scene. Each simulated object is assigned physical properties and motion constraints according to its intended role, determining how it responds to gravity, contact, and user input.

Static structures provide fixed support and collision boundaries. Movable rigid objects receive mass, inertia, and friction parameters, while articulated components are connected by joints that specify their allowed motion. MuJoCo can also represent deformable objects whose shapes change under load, such as ropes, fabrics, and soft cushions. Their elastic properties and damping govern bending, stretching, or compression, while attachment and contact constraints determine how they connect to and interact with the surrounding scene.

We first evaluate scripted interactions offline to check the assembled model. At each simulation step \(t\), actuator commands and external forces specified by the script form the input \(u_t\). MuJoCo integrates the dynamics subject to contact and joint constraints,
\begin{equation}
    x_{t+1} = \operatorname{Step}^{\mathrm{MuJoCo}}_{\Phi}(x_t,u_t),
    \label{eq:wc2-simulation}
\end{equation}
where \(x_t\) contains the model's generalized positions and velocities. Recorded body trajectories are replayed on the original assets in Blender using shared object identities and local offsets. This replay enables visual inspection of support and collision alignment alongside numerical checks of penetration and unintended motion. Blender also provides supplementary cloth simulation and cached deformation for offline inspection. Detected issues guide updates to collision geometry, physical parameters, or asset placement, after which the affected interactions are simulated again.

We use the same verified model for real-time exploration and interaction. Characters can move through the scene and interact with objects under user control or as specified in the world script. MuJoCo resolves contacts and computes the resulting motion of the simulated bodies. The browser viewer applies their poses to the corresponding visual assets and interpolates between simulation updates.

%% file: sections/3.experiments.tex
\section{Experiments}
\label{sec:experiments}

We first describe the experimental setup for WorldClaw 2.0, including the models used for initial scene construction and subsequent refinement. We then present qualitative results for static environments, examining their spatial layout, object geometry, and surface appearance. Finally, we examine dynamic scenes, focusing on character motion and the interaction response of objects to contact and applied forces in simulation.

\subsection{Implementation Details}

We use Hy4 for planning and initial scene construction. Given text instructions, reference images, or coarse 3D geometry, Hy4 produces a world script, constructs the terrain, and establishes the layout of structures and objects. For each object, the scene agent generates a mesh with Hunyuan3D~3.6, retrieves an existing model from internal game asset library, or writes and executes modeling codes. We use either GPT-6.3 Astra or Claude Opus 5.5 for refinement. Guided by the world script and rendered views of the assembled scene, the refinement agent adjusts terrain relief and local surface detail alongside the geometry, materials, and placement of scene objects.

\subsection{Qualitative Results}
\label{sec:wc2-static-results}

\begin{figure}[H]
    \centering
    \includegraphics[width=\linewidth]{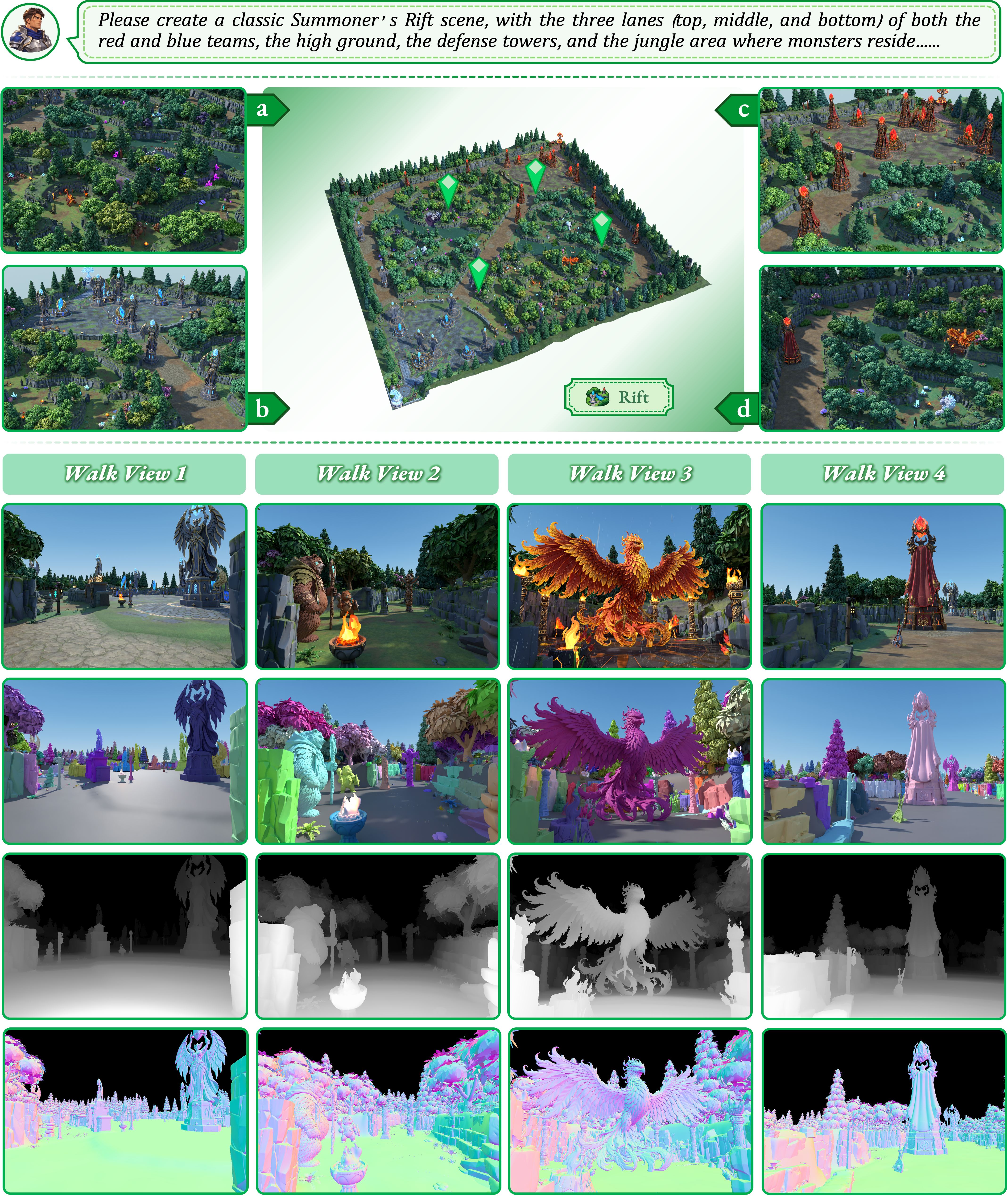}
    \caption{\textbf{Three-lane arena in a forested rift.}
    Defensive towers guard the red and blue bases, and a river runs through the jungle between the lanes.}
    \label{fig:case_scene_1}
\end{figure}

\begin{figure}[H]
    \centering
    \includegraphics[width=\linewidth]{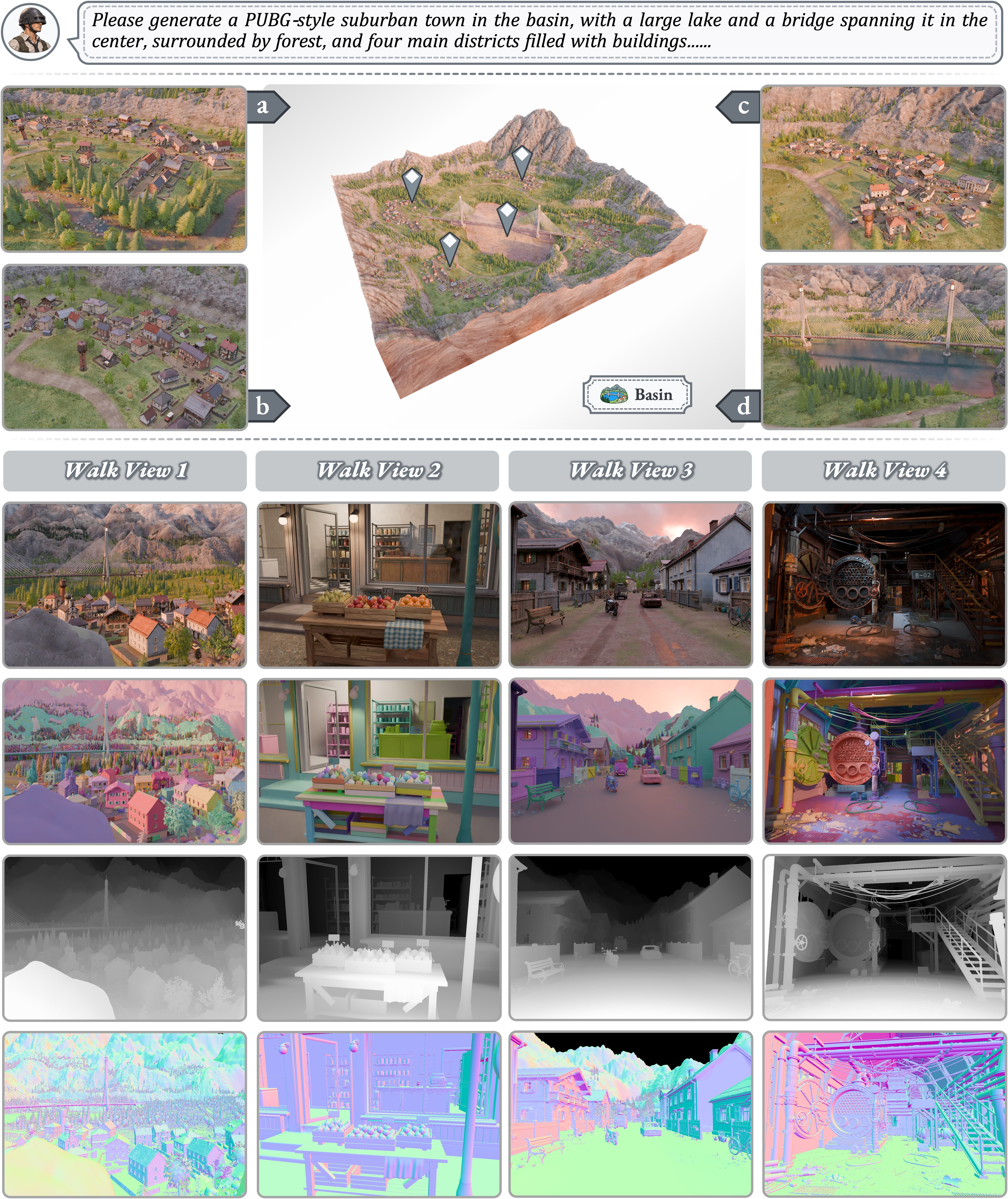}
    \caption{\textbf{Lakeside town in a mountain basin.}
    A cable-stayed bridge links residential neighborhoods on opposite shores of a lake surrounded by wooded slopes.}
    \label{fig:case_scene_2}
\end{figure}

\begin{figure}[H]
    \centering
    \includegraphics[width=\linewidth]{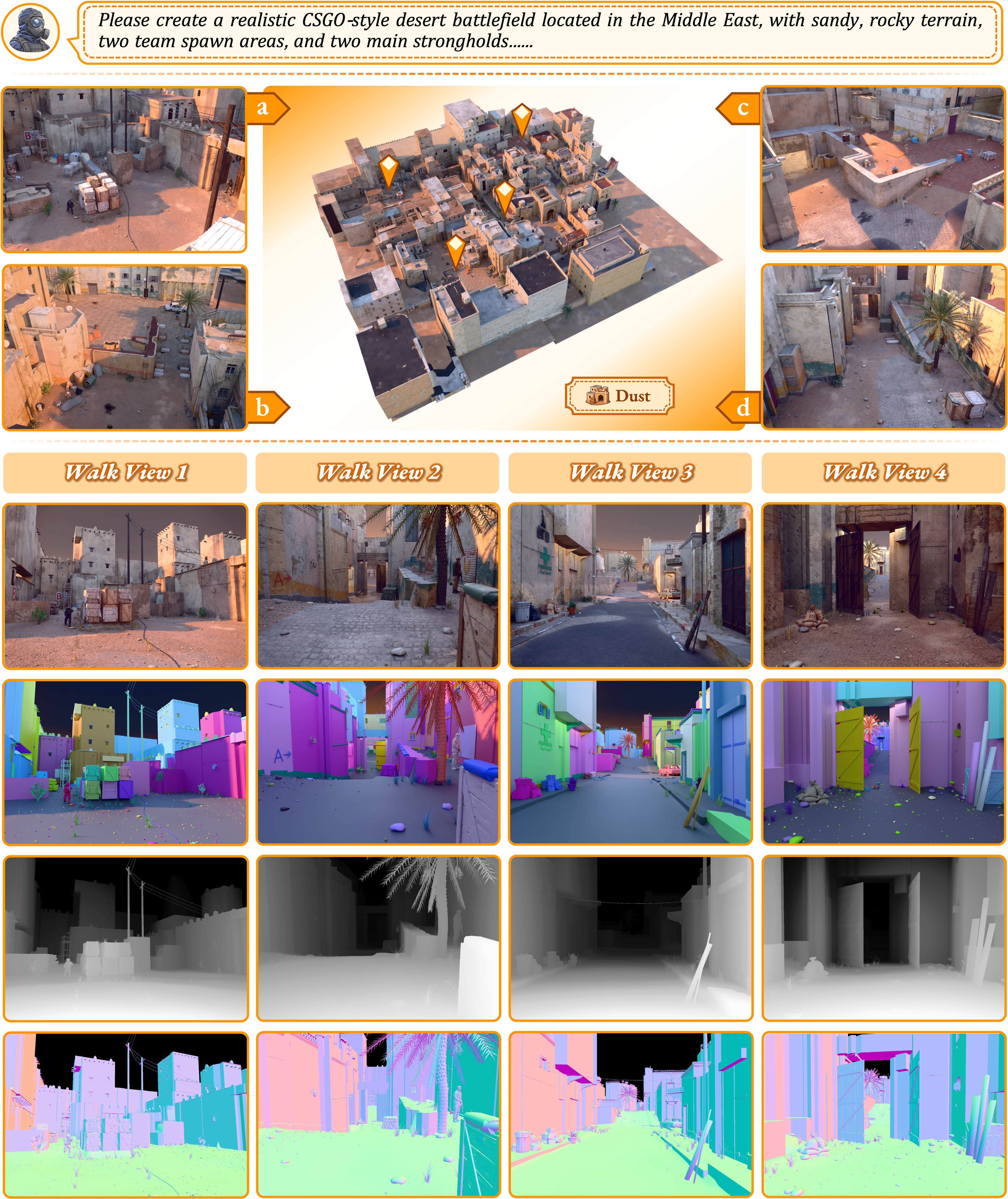}
    \caption{\textbf{Desert town with dusty alleys and courtyards.}
    Gateways between flat-roofed buildings open onto squares lined with weathered walls and stacks of crates.}
    \label{fig:case_scene_3}
\end{figure}

\begin{figure}[H]
    \centering
    \includegraphics[width=\linewidth]{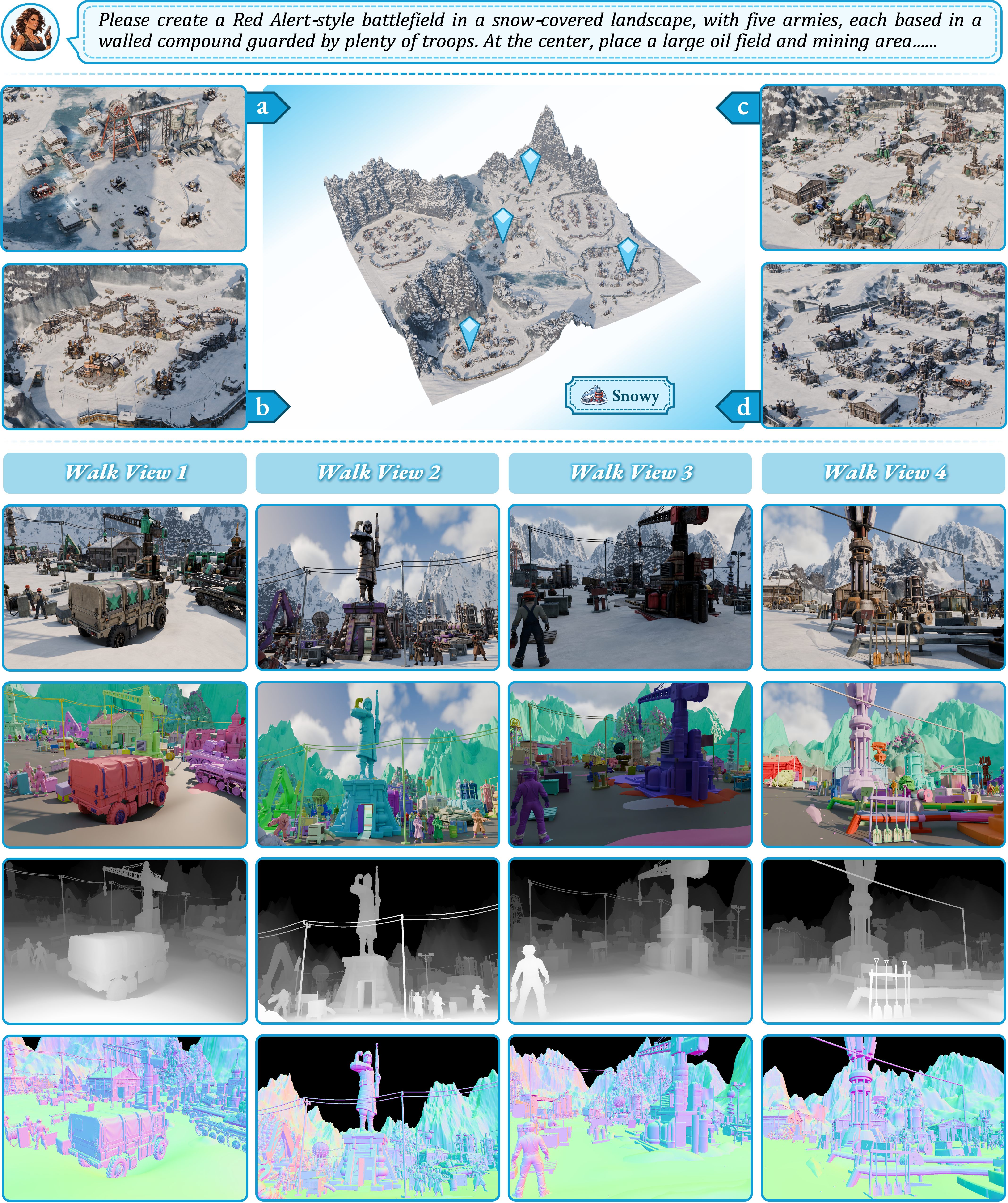}
    \caption{\textbf{Industrial bases in a snowy valley.}
    Walled compounds surround a central mining site, with cranes, pipes, and service vehicles on the valley floor.}
    \label{fig:case_scene_4}
\end{figure}

\begin{figure}[H]
    \centering
    \includegraphics[width=\linewidth]{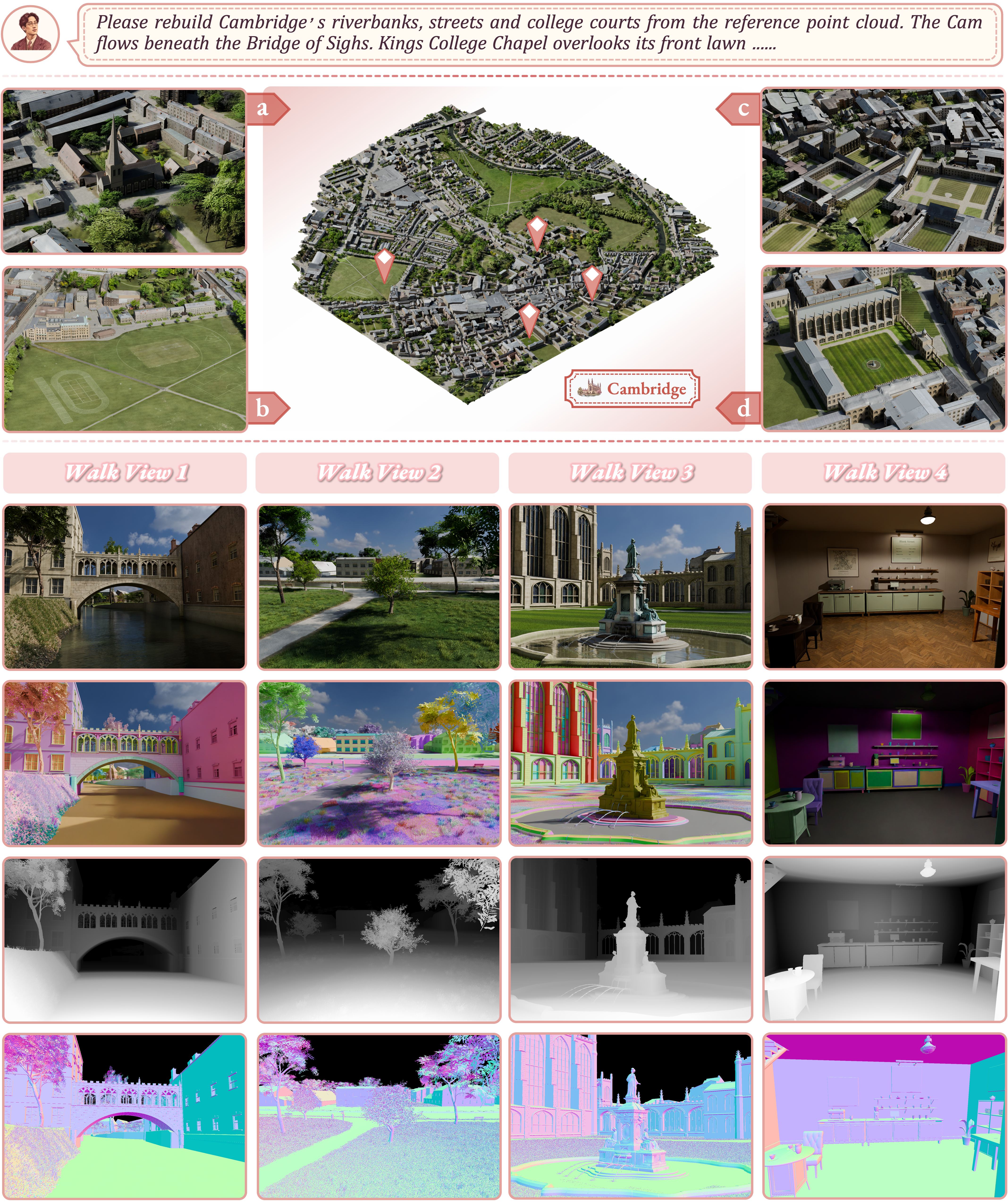}
    \caption{\textbf{Cambridge's riverbanks and college courts.}
    A large-scale but sparse point cloud guides the layout of the riverside streets and college grounds.
    The Bridge of Sighs spans the River Cam, and King's College Chapel overlooks its front lawn.}
    \label{fig:case_scene_5}
\end{figure}

\begin{figure}[H]
    \centering
    \includegraphics[width=\linewidth]{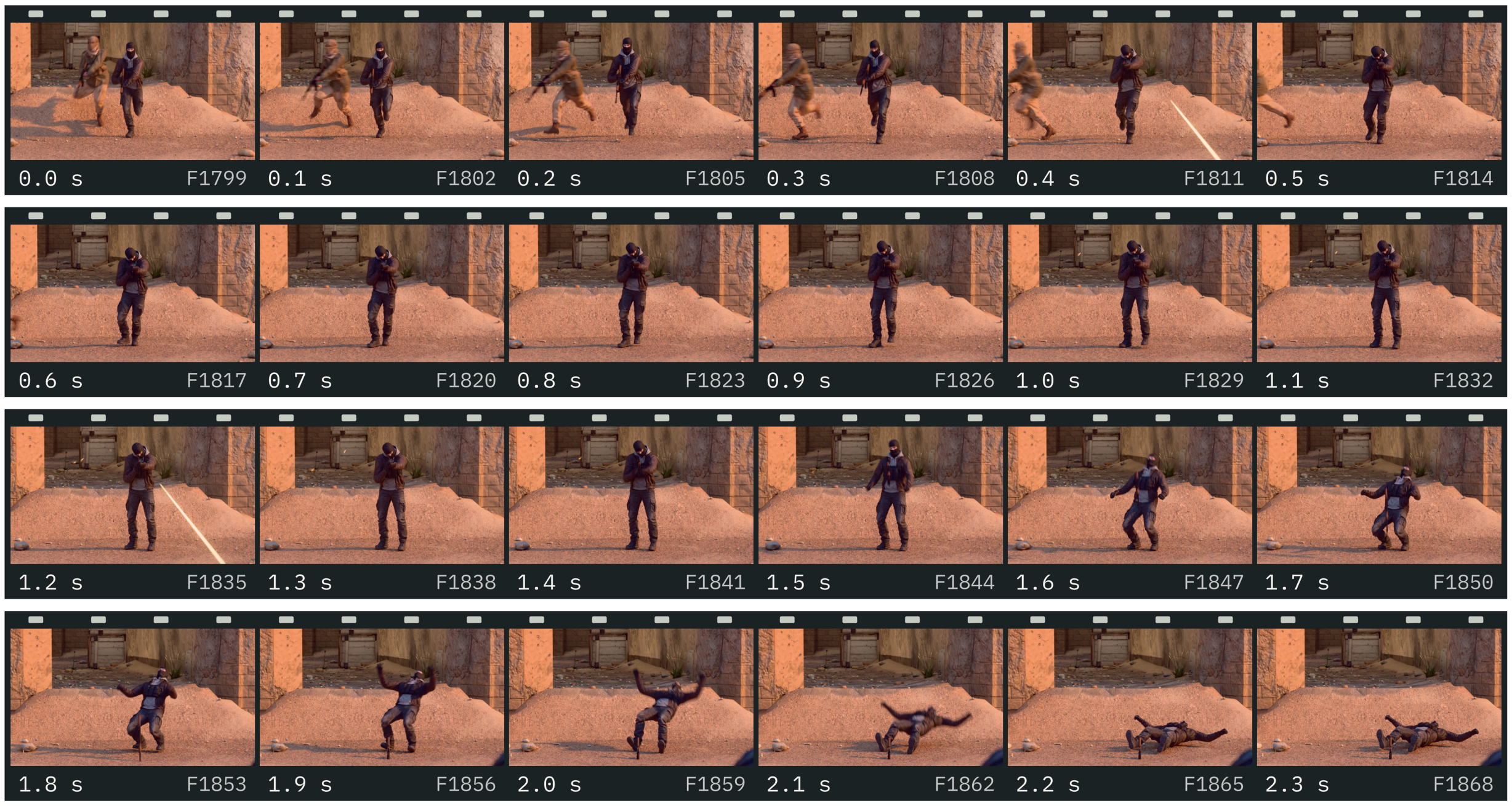}
    \caption{\textbf{Character motion and knockdown in a desert firefight.}
    Two characters run into view. The character in the foreground raises a rifle, takes aim, and falls backward after being hit.}
    \label{fig:dynamic-character}
\end{figure}

WorldClaw 2.0 uses a world script to plan terrain and object placement around the spatial relationships in the prompt. The \emph{Rift} prompt invokes forested rift and explicitly requests three lanes and a jungle. In the generated arena, the lanes connect red and blue bases at opposite corners, towers mark the approaches, and wooded clearings separate the routes (Figure~\ref{fig:case_scene_1}). For the \emph{Basin}, the prompt places a bridge and lake at the center of a suburban settlement. Clusters of houses occupy the low ground around the lake, and the bridge spans the water between neighborhoods (Figure~\ref{fig:case_scene_2}). The \emph{Dust} prompt calls for a desert map with two strongholds. Narrow streets converge on enclosed courtyards, and a painted site marker identifies one approach at street level (Figure~\ref{fig:case_scene_3}). In \emph{Snowy}, the requested relationship between faction bases and a central resource site determines the placement of the walled compounds around the mining installations on the snow-covered valley floor (Figure~\ref{fig:case_scene_4}). In \emph{Cambridge}, a large, sparse point cloud guides the layout of the river and the surrounding street network. In the overview, open fields follow a bend in the River Cam, while college buildings enclose a series of rectangular courts within the denser city center (Figure~\ref{fig:case_scene_5}).

For walk views, the choice and treatment of individual assets give each environment the visual character specified in its prompt. In \emph{Rift}, blue accents on the sculpted stone towers and red crystals on the opposing towers distinguish the two sides, while a golden phoenix among lit braziers identifies a jungle clearing as a monster camp (Figure~\ref{fig:case_scene_1}). In \emph{Basin}, pitched-roof houses, fenced yards, and parked motorcycles establish the everyday scale of a PUBG-style town. The bridge pylons remain visible above the rooftops, anchoring these residential streets within the larger map (Figure~\ref{fig:case_scene_2}). In \emph{Dust}, worn plaster, exposed masonry, and uneven paving carry the requested desert setting through to the street surfaces, while stacked crates and painted site markings distinguish the courtyards and their approaches (Figure~\ref{fig:case_scene_3}). In \emph{Snowy}, the same faction colors recur on towers, cranes, and vehicles within individual compounds. These accents stand out against the snow, making affiliation legible from both the overhead strategy view and the ground (Figure~\ref{fig:case_scene_4}). Across the walk views, depth maps reveal the relative distances and occlusion relationships between visible surfaces. Surface normal maps highlight changes in local orientation and curvature, while instance maps delineate individual objects independently of their material or color. Together, these renderings show how object placement and surface geometry contribute to the appearance of the assembled scene. In \emph{Cambridge}, traceried windows line the Bridge of Sighs above its single stone arch. From the lawn, King's College Chapel is recognizable by its tall pointed windows and slender corner pinnacles (Figure~\ref{fig:case_scene_5}).

\begin{figure}[H]
    \centering
    \includegraphics[width=\linewidth]{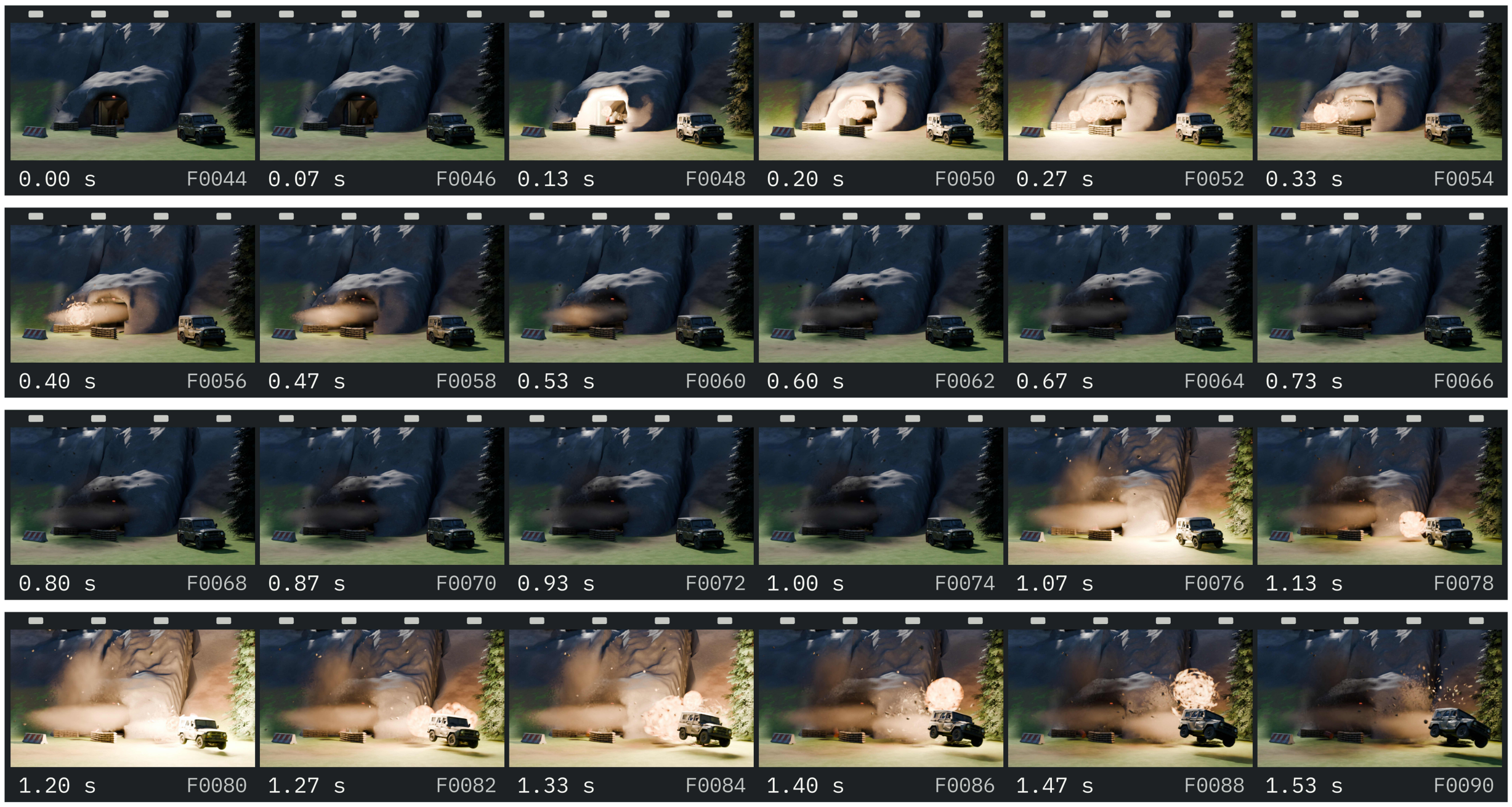}
    \caption{\textbf{Blast-induced vehicle motion at a tunnel entrance.}
    A flash lights the tunnel mouth before a second blast lifts and tilts the parked vehicle.}
    \label{fig:dynamic-vehicle}
\end{figure}

\subsection{Dynamic Visualizations}
\label{sec:wc2-dynamic-results}

Figure~\ref{fig:dynamic-character} shows how locomotion, prop handling, and a scripted hit response are coordinated on the same character rig. Motion retargeted to the skeleton drives the skinned mesh throughout the sequence. The foreground character raises the rifle while still running, with the arms drawing the prop toward the shoulder as the legs complete the final stride. By \(0.8\,\mathrm{s}\), both feet are planted and the character holds the aiming pose until the hit interrupts it. At approximately \(1.5\,\mathrm{s}\), the arms drop and the torso begins to tip backward. The knees then bend as the hips descend, and by \(2.2\,\mathrm{s}\) the character is lying on the ground with both arms extended.

Figure~\ref{fig:dynamic-vehicle} shows the rigid-body response of a parked vehicle to a scripted impulse in MuJoCo. The first flash at \(0.13\,\mathrm{s}\) illuminates the tunnel mouth and the vehicle, which remains in its initial pose as smoke spreads across the entrance. A second blast occurs beside the vehicle. Between \(1.20\) and \(1.53\,\mathrm{s}\), the wheels clear the ground and the vehicle moves to the right relative to the stationary roadside barriers. Over the same interval, the roofline tilts as the vehicle rotates. Both translation and rotation continue as the flash fades, making the simulated motion visible beyond the duration of the lighting effect.

%% file: sections/4.relatedwork.tex
\section{Related Work}

\subsection{Procedural Content Generation}
\label{sec:related-procedural}

Procedural generators describe a scene through rules that couple the shapes of its elements to their arrangement. A river network can guide the formation of surrounding terrain, while a building grammar can align windows and other repeated elements as facade dimensions change~\cite{genevaux2013terrain,muller2006procedural}. The same principle extends to natural environments, furnished interiors, and articulated assets whose geometry and joints are generated together~\cite{raistrick2023infinite,raistrick2024infinigen,joshi2025articulated}. Language-guided systems translate a scene description into a choice of generators and parameter values~\cite{zhou2025scenex,liu2026landcraft}. This gives creators control over variation within a family of scenes, although introducing a new structure or mechanism may require extending the underlying rules.

\subsection{Visual-Prior-Based Generation}
\label{sec:related-visual}

Visual-prior-based methods draw on the diversity of image and video generators to synthesize observations that can be reconstructed as textured meshes or 3D Gaussians. A panorama establishes the appearance and layout in all directions from one position, while a sequence of generated views provides additional coverage as the camera moves~\cite{hollein2023text2room,zhou2024dreamscene360,hy2026hy}. The resulting geometry depends on both view coverage and agreement among the observations. In particular, the back of an object may remain occluded even when its visible surfaces are well reconstructed. Object-level methods address this ambiguity by completing individual shapes and estimating their poses in the scene, yielding assets that can subsequently be moved or replaced~\cite{shi2026scenemaker,yao2025cast}.

\subsection{Native 3D Generation}
\label{sec:related-native3d}

Native 3D methods learn scene geometry directly in a volumetric representation or a learned 3D latent space, so all camera views share the same underlying surfaces. Hierarchical sparse grids represent broad scene structure at coarse resolution and allocate finer detail to occupied regions~\cite{ren2024xcube}. To extend a scene beyond a single volume, progressive methods generate neighboring blocks conditioned on the geometry already present~\cite{wu2024blockfusion}. Another strategy refines overlapping patches under a shared coarse layout, encouraging neighboring regions to agree at their boundaries~\cite{meng2025lt3sd}. These strategies extend spatial coverage, while the range of shapes and layouts a model can synthesize still depends on the diversity of its 3D training scenes.

\subsection{MLLM Agents for 3D Scene Generation}
\label{sec:related-llm_driven}

Language-guided scene planners translate a brief into a set of objects and spatial relationships~\cite{yang2024holodeck}. Multimodal large language model (MLLM) agents carry this reasoning into scene construction. After placing an object, an agent can inspect a render, query its pose, or check its support before choosing the next operation~\cite{yang2026sceneweaver,pfaff2026scenesmith,xia2026sage}. Maintaining a record of which requirements have been met allows later instructions to target particular objects while preserving earlier decisions~\cite{xu2026muse}. A complementary strategy represents the scene as a hierarchy of programs. A component can then be refined against a reference view and inspected again in the assembled scene, where errors in scale or alignment become apparent~\cite{li2026recursiveworlds}.

The choice of modeling tool depends on which properties of an asset the creator needs to control. For regular structures, a program can express dimensions, symmetry, and spacing directly, so changing the width of a railing can also update its repeated supports. Assets with distinctive silhouettes or detailed surfaces can instead be retrieved or synthesized as textured meshes. Articulated objects require a description of how the parts fit and move, including joint axes, limits, and collision geometry that can be checked over the motion range~\cite{pfaff2026scenesmith,cai2026artisan}. General-purpose agents already operate across several of these representations. BenchCAD~2.0 evaluates GPT-6 Astra and Claude Opus~5.5 on mechanical parts and assemblies specified by drawings or rendered views~\cite{benchcad2026v2}. On Frontier3DBench, Opus~5.5 in Claude Code led the evaluated configurations on text-guided Blender object creation, while Astra in Codex led on interactive Unreal Engine world construction~\cite{lin2026frontier3dbench}.

The intended activity determines what must be verified in the assembled scene. In games, object identities and event bindings must survive engine conversion so the correct object responds to player input. Agents can retain a common scene description across engines, repair interactions using playtests, and deliver playable prototypes, as demonstrated with GPT-6 Astra in Playbot~\cite{li2026sceneagent,wu2026code2games,openai2026playco}. In robotics, simulators can test whether a robot can reach and operate a movable part and whether the resulting state permits the next action. These checks inform revisions to object placement, physical parameters, or the task itself~\cite{xiao2026roomwright,qin2026embodiedsmith,zhang2026code2worlds2}. Other applications require different outputs. Film previsualization retains editable camera and character trajectories in a Blender blockout~\cite{chang2026mave}. Architectural and engineering demonstrations have used GPT-6 Astra to transfer operable doors and drawers from Blender to Unreal, and GPT-6.2 Astra to animate a vehicle from a scripted suspension simulation~\cite{ricouard2026architecture,openai2026astra62}.

%% file: sections/6.conclusion.tex
\section{Conclusion}
\label{sec:conclusion}

We introduced \textbf{WorldClaw~2.0}, a multi-agent framework for generating editable 3D worlds with animated characters and real-time physical interactions. Starting from text, reference images, or coarse 3D geometry, the agents use a shared world script to construct the environment, give objects movable parts, and adapt motion to human, animal, and mechanical characters. Creators can test a scripted activity offline and explore the same scene in real time using a common MuJoCo model. Across the qualitative examples, the resulting worlds reflect the requested layouts and visual styles, while the dynamic sequences show character motion and object responses to applied forces.

WorldClaw~2.0 currently uses Hy4 for planning and initial construction, reserving more expensive models for refinement. In the longer term, as open-weight multimodal models such as those in the Hy series mature, a single locally deployed backbone could support these roles, with each agent retaining its own tools and harnesses. Local deployment would allow studios to work with unreleased assets in-house, while access to the model weights would allow them to re-train or fine-tune the backbone on artists' feedback. The same adapted model could then apply the project's modeling conventions when constructing new assets and check for violations of those conventions during review. In this way, corrections made during refinement could improve the first draft of the next scene.

%% file: sections/appendix.tex
\section{Additional Results}
\label{sec:wc2-additional-results}

\begin{figure}[H]
    \centering
    \includegraphics[width=\linewidth]{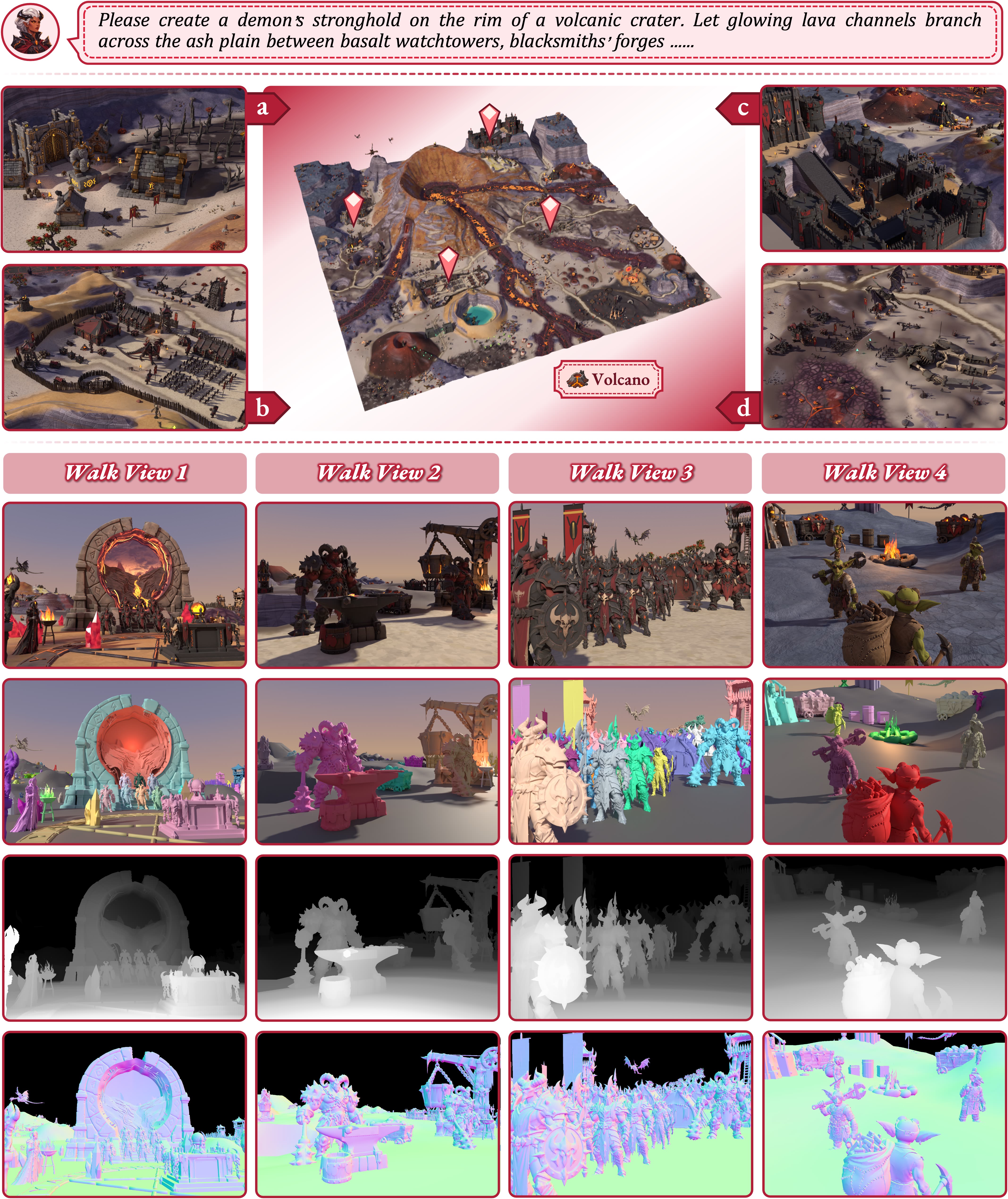}
    \caption{\textbf{Demon stronghold on the rim of a volcanic crater.}
    Lava channels branch across the ash plain below the fortress, where armored troops gather under red banners near the forges.}
    \label{fig:wc2-supp-volcano}
\end{figure}

\begin{figure}[H]
    \centering
    \includegraphics[width=\linewidth]{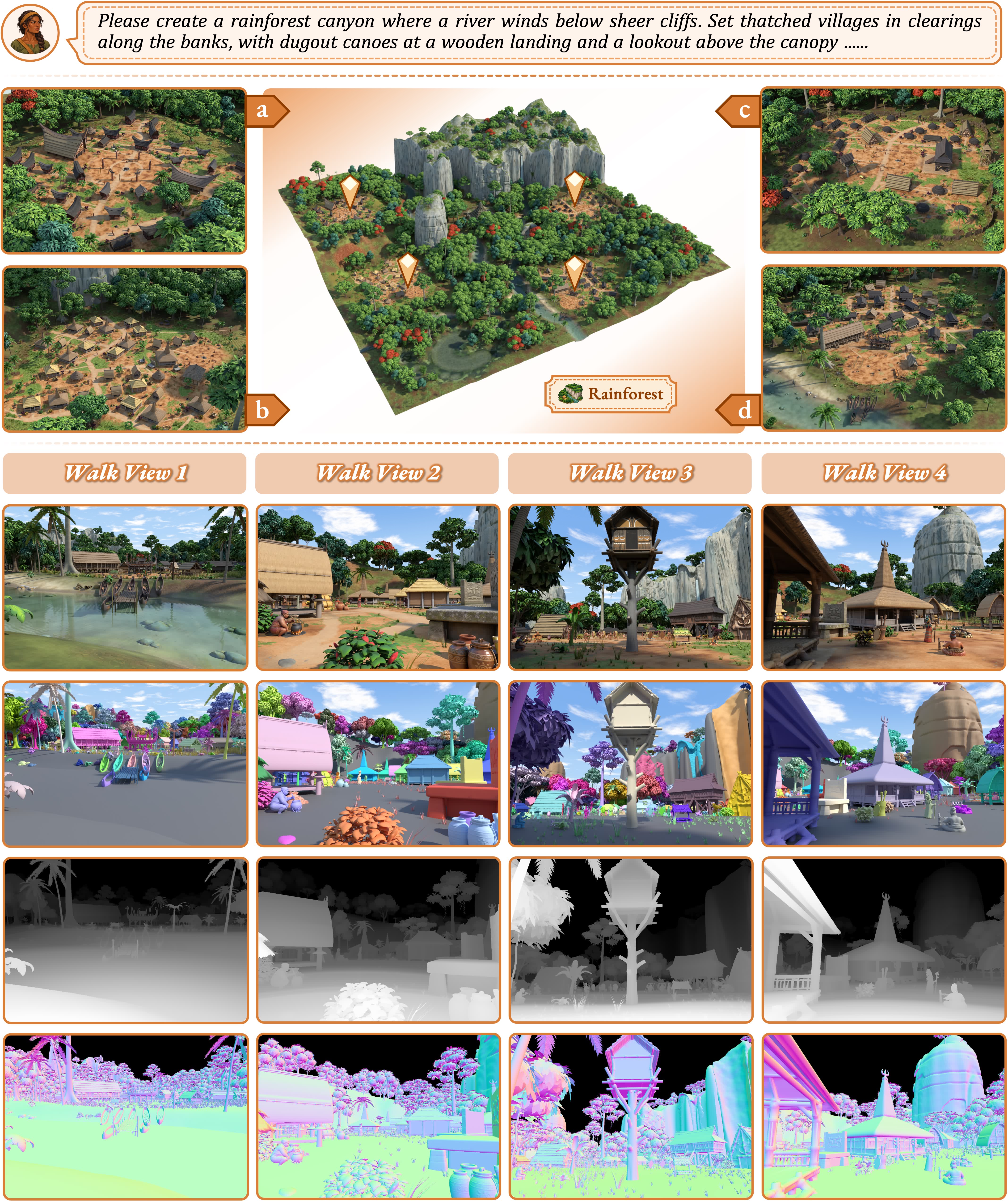}
    \caption{\textbf{Riverside villages in a rainforest canyon.}
    Thatched houses cluster in forest clearings below sheer cliffs, and dugout canoes line a wooden landing on the riverbank.}
    \label{fig:wc2-supp-rainforest}
\end{figure}

\begin{figure}[H]
    \centering
    \includegraphics[width=\linewidth]{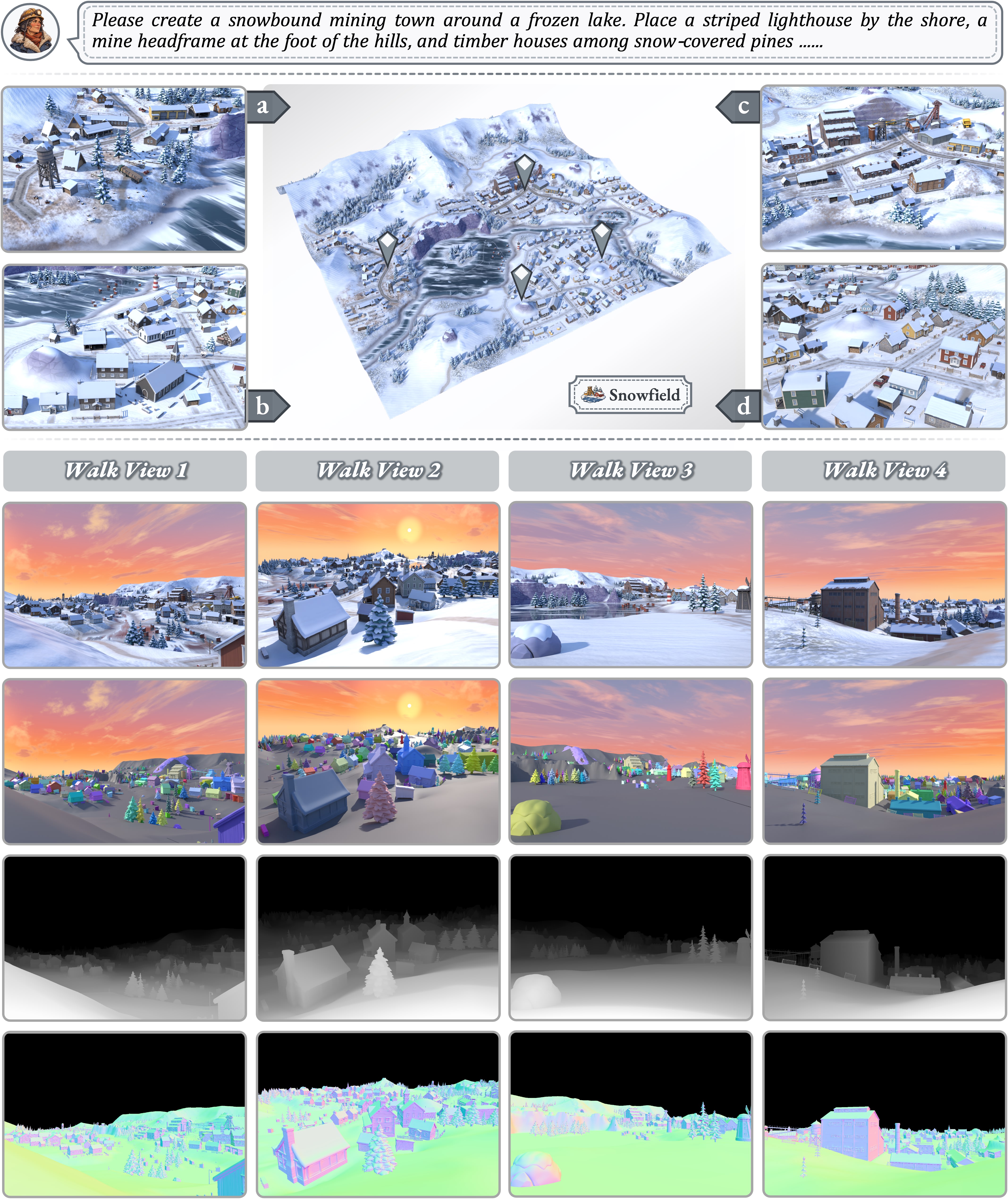}
    \caption{\textbf{Snowbound mining town on a frozen lake.}
    A striped lighthouse marks the shore, while a mine headframe rises behind the timber houses at the foot of the hills.}
    \label{fig:wc2-supp-snowfield}
\end{figure}

\begin{figure}[H]
    \centering
    \includegraphics[width=\linewidth]{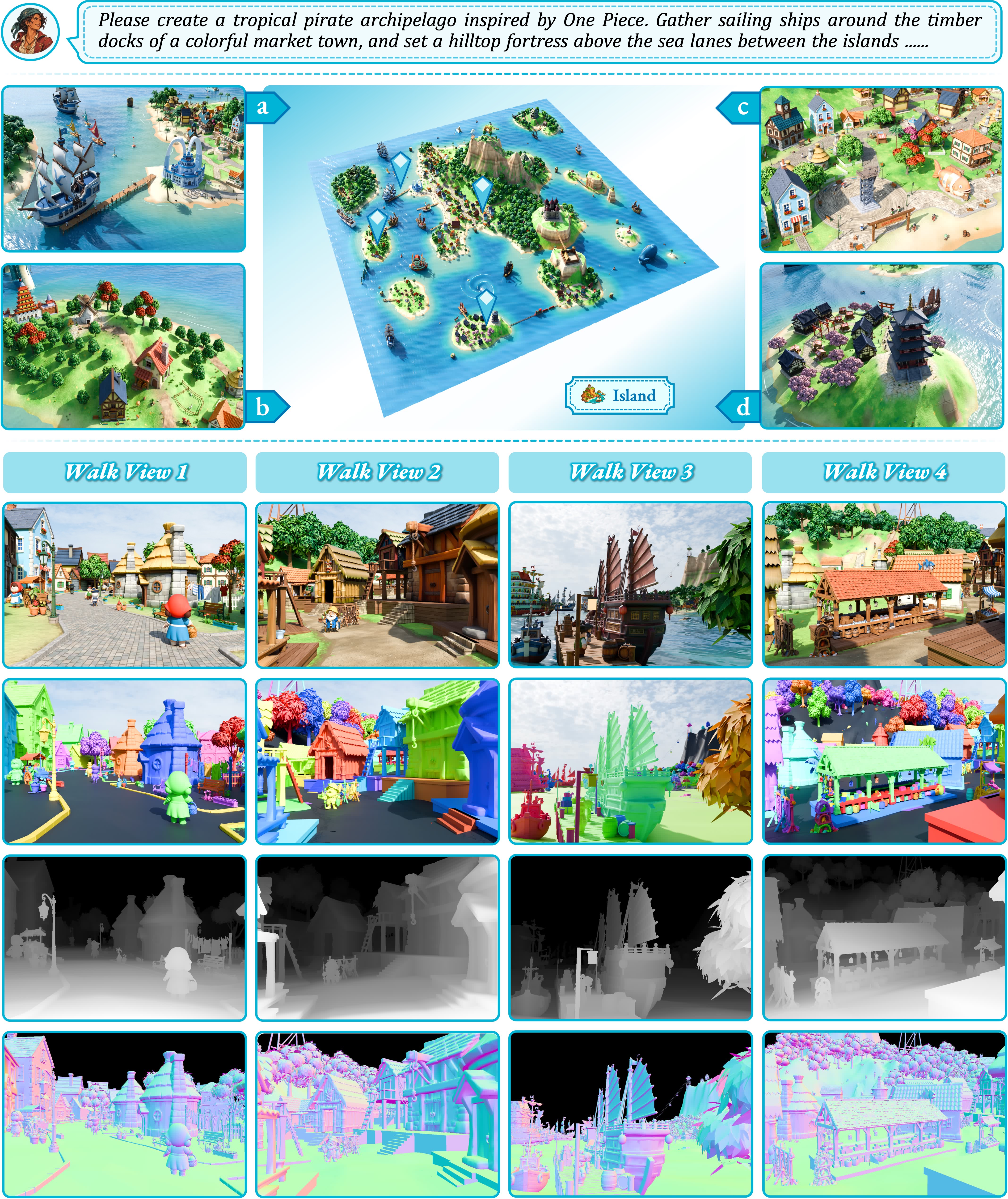}
    \caption{\textbf{Market port in a tropical pirate archipelago.}
    Sailing ships berth at the town's timber docks, and a hilltop fortress overlooks the channels between the islands.}
    \label{fig:wc2-supp-archipelago}
\end{figure}

Figures~\ref{fig:wc2-supp-volcano}--\ref{fig:wc2-supp-archipelago} show four additional environments generated by WorldClaw~2.0.
Each overview shows how the terrain shapes the layout of a stronghold or settlement. Four ground-level views show the same environment at the scale of its buildings and inhabitants, with corresponding instance, depth, and surface normal maps.

In \emph{Volcano}, a dark fortress overlooks an ash plain cut by branching lava channels. At ground level, a stone portal echoes the orange glow of the lava, while a horned smith at an anvil and ranks of armored figures beneath red banners distinguish the forge from the mustering ground (Figure~\ref{fig:wc2-supp-volcano}).
In \emph{Rainforest}, a winding river links village clearings beneath sheer cliffs. Dugout canoes line a wooden landing below a thatched hall, and the canyon wall remains visible behind a timber lookout, even from within the village (Figure~\ref{fig:wc2-supp-rainforest}).
In \emph{Snowfield}, residential streets follow the shores of a frozen lake, with the mine set against the hills. A striped lighthouse marks the water's edge, while the mine headframe remains visible above the snow-covered roofs, making the industrial district easy to locate from a residential street (Figure~\ref{fig:wc2-supp-snowfield}).
In \emph{Island}, a windmill among gabled houses and a tiered tower above pink-blossomed trees give neighboring islands distinct silhouettes. At the port, a red-sailed ship lies alongside a timber quay lined with barrels, and an open-sided stall displays goods beneath a tiled roof (Figure~\ref{fig:wc2-supp-archipelago}).

\section{Contributors}
\label{sec:contributors}

\noindent Project Sponsor: \textbf{Yonglong Tian}.

\noindent Project Leader: \textbf{Chunchao Guo}, \textbf{Yang Li}.

\noindent Contributor List: \textbf{Jinpeng Li}, \textbf{Yuxin Wen}, \textbf{Keyang Ye}, \textbf{Hanze Jia}, \textbf{Yang Li}, \textbf{Chunchao Guo}, \textbf{Yonglong Tian}.

